\documentclass{esannV2}
\usepackage{graphicx}
\usepackage[latin1]{inputenc}
\usepackage{xcolor}
\usepackage{cancel}
\usepackage{amssymb,amsmath,array}

\title{Conditioning Placement and Inter-Agent Propagation in Joint Diffusion Models}
\author{Annajoyce Mariani$^1$, Kira Maag$^2$, Hanno Gottschalk$^1$
\vspace{.3cm}\\
1. Technical University of Berlin, Germany, \{mariani,gottschalk\}@math.tu-berlin.de
\vspace{.1cm}\\
2. Heinrich Heine University D\"usseldorf, Germany, kira.maag@hhu.de
}

\begin{document}

\maketitle


\begin{abstract}
In a generative model for multi-agent behavior, conditioning one agent can affect the behavior of other generated agents. In iterative generators such as diffusion models, the extent of this propagation may depend on where the condition is introduced, and subsequent denoising steps can provide an indirect propagation path even when the input is introduced after all inter-agent attention operations in the current step. We investigate this effect in a transformer-based diffusion model for multi-agent trajectory generation, injecting the condition at different points relative to inter-agent attention. Using matched-noise intervention pairs, we quantify the magnitude and selectivity of intervention-induced changes across agents and track their evolution throughout denoising. We show that conditioning after all inter-agent attention operations produces no detectable changes in other agents' trajectories in early denoising steps, but its influence grows in later iterations. The sharpest difference in propagation strength occurs across the inter-agent-attention boundary, indicating that access to within-step inter-agent communication is a key determinant of intervention propagation.
\end{abstract}


\section{Introduction and Related Work}
Generative models are increasingly used to synthesize complex, structured data across a range of domains~\cite{Zhang2026_FasterDiffusion,mariani2025}, and conditioning provides a means to steer them toward desired outcomes. In multi-agent trajectory generation, in fields such as robotics, automated driving, or social simulation, changing one agent's maneuver can induce reactions in others. Such changes may be necessary for a coherent result, but can also constitute unwanted interference and restrict targeted editing of behavior. Evaluating controllability therefore requires looking beyond whether the target follows a condition to understand how its effects propagate.
The placement of conditioning can influence this propagation. Tolstaya et al.~\cite{Tolstaya2021} found that early fusion of a query trajectory improves conditional behavior prediction compared to late fusion, while RESET~\cite{RESET2023} demonstrated that late conditioning can remain effective for a trajectory-set classification decoder. DiC~\cite{Tian2025DiC} reports performance differences across conditioning positions within convolutional blocks. However, these works do not examine how placement of the condition for a single agent affects the propagation across jointly generated agents.
\begin{figure}[bt]
    \centering
    \includegraphics[width=1\linewidth]{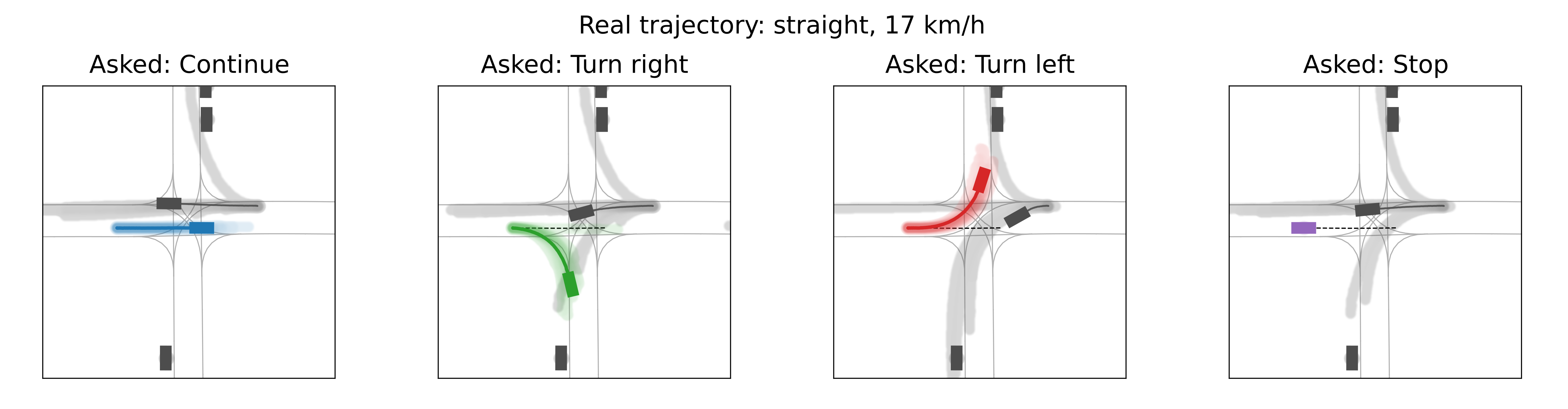}
    \caption{Examples of generated scenes under the same command for the ego agent (colored). Each command is sampled 30 times under different noise.}
    \label{fig:example_trajectory}
\end{figure}
In diffusion models, a condition injected after inter-agent communication cannot directly affect other agents within that denoising step, but may do so in subsequent iterations. Related work studies denoising sensitivity through Jacobian-based measures~\cite{Ren2026Fisher} and the accumulation of conditioning effects across diffusion steps~\cite{song-etal-2026-diva}. How effectively subsequent denoising compensates for the absence of a same-step communication path, and how selectively the resulting influence propagates across agents, has not been systematically characterized in the literature. 
We study this question using a conditional variant of the joint transformer-based diffusion model DJINN~\cite{niedoba2023djinn}, which jointly generates vehicle trajectories from the observed past and scene map (see Figure~\ref{fig:example_trajectory}). We inject a maneuver condition for one target vehicle at three locations: before the first inter-agent attention block, immediately before the final one, or immediately after it. The latter two placements isolate access to this final communication step. We thus study how command injection to one agent affects other agents, and how these effects evolve during denoising.

\section{Method Description}
\label{sec:method}

\begin{figure}
    \centering
    \includegraphics[width=1.0\linewidth]{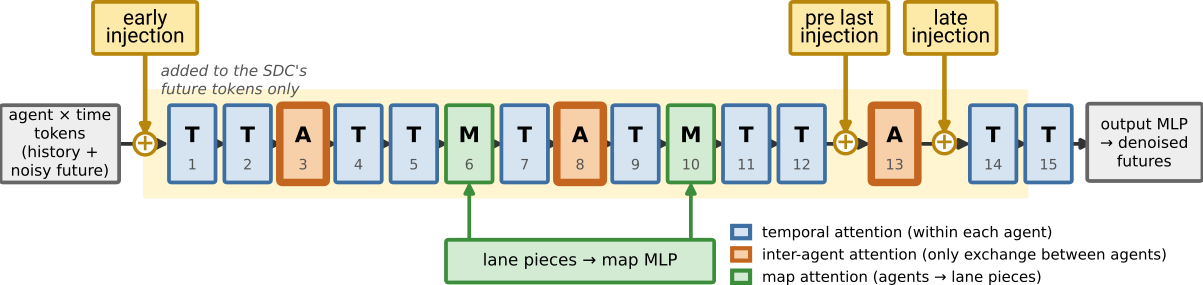}
    \caption{Schematics of the denoiser, with the three options for condition injection.
    }
    \label{fig:architecture_injection}
\end{figure}

\emph{Joint Generation and Conditioning Placement.} \hspace{0.3ex}
We implement a conditional variant of DJINN~\cite{niedoba2023djinn}, whose transformer denoiser jointly generates agent trajectories conditioned on the observed past and scene map.
Temporal self-attention blocks allow each agent to attend to its own trajectory, while inter-agent operations allow agents to attend to each other. The denoiser architecture is schematized in Figure \ref{fig:architecture_injection}.
We additionally condition the model on a maneuver command specifying direction and target speed at the end of the trajectory, whose representation is mapped by an MLP to a 256-dimensional embedding and added to the target-agent representation.
To study how the placement of the conditioning affects interaction modeling, we compare three injection points while keeping the command representation fixed: 
(i) \textbf{early}, where the command is injected before inter-agent communication, (ii) \textbf{pre-final}, where it is injected just before the last cross-attention block, and (iii) \textbf{late}, where it is injected after the last cross-attention block.

The pre-final and late variants therefore differ only in whether the conditioned representation passes through the final inter-agent attention operation, isolating the effect of this last communication step.

\emph{Measurement of Intervention Propagation.} \hspace{0.3ex}
To isolate the effect of a semantic intervention from sampling variability, we compare generated scenes while keeping the initial diffusion noise fixed. For scene \(s\), initial noise \(z\), and a command \(c\) applied to agent \(j\), let \(\tau_i(s,c_j,z)\) denote the generated trajectory of any agent \(i\). The response of agent \(i\) to changing agent \(j\)'s command from \(c\) to \(c'\) is
\[
    R_{j\rightarrow i}(c,c';z)
    = d\!\left(\tau_i(s,c_j,z),\tau_i(s,c'_j,z)\right),
\]
where \(d\) measures trajectory displacement, aggregated over time steps.

\emph{Propagation Throughout Denoising.} \hspace{0.3ex}
To track the propagation of the condition during iterative generation, we measure the differences between denoised trajectory estimates at each sampling step for matched-noise command pairs. For early and pre-final conditioning, command-dependent information can reach other agents through inter-agent attention within the same denoising evaluation. In contrast, late conditioning can affect other agents only through subsequent denoising steps, after changes to the commanded agent enter the evolving joint state. Tracking response across iterations therefore reveals whether repeated denoising compensates for the missing direct communication path.
We quantify propagation relative to the command-induced response of the ego agent, yielding a propagation gain in meters of neighboring-agent response per meter of the ego agent's displacement.
We evaluate this separately for interaction-relevant and uninvolved agents to distinguish selective from indiscriminate propagation.
\section{Experimental Setup}
\label{sec:experimental_setup}

\emph{Dataset and Training.} \hspace{0.3ex}
We train our models on 400k 8-second scenes from the Waymo Open Motion Dataset \cite{waymo}.
We extract semantic commands deterministically based on the change in vehicle heading across the trajectory and on map geometry. Direction is represented by a one-hot encoding per class, while speed is represented by a soft encoding over 25 reference speeds from 0 to 120 km/h in 5 km/h increments, together with an indicator specifying whether a speed command is provided.
The first 2\,s of each trajectory are observed and provided as conditioning, while diffusion noise is applied to the subsequent 6\,s prediction horizon. The road map is encoded as a fixed-length sequence of ego-relative 2D points. For each conditioning placement ablation, we train two models with independent random seeds. All models share the same architecture, training data, and optimization procedure and differ only in where the conditioning signal is injected.
Following DJINN \cite{niedoba2023djinn}, we use the Elucidated Diffusion Model framework of Karras et al. \cite{NEURIPS2022_a98846e9} and deterministic sampling with a second-order Heun solver, with 30 sampling steps. During training, we drop the condition with probability 0.2 for classifier-free guidance \cite{ho2022classifierfreediffusionguidance}, and use $w=1$ at inference, i.e., without additional guidance amplification.

\emph{Evaluation Protocol.} \hspace{0.3ex}
We evaluate intervention propagation on 1,000 held-out scenes. For each scene, we use the same command pairs and initial noise realizations across all conditioning placements, enabling controlled same-noise comparisons between ablations.
We classify agents as interaction-relevant ("involved") if they pass within 5\,m of the controlled
trajectory, and less relevant ("uninvolved") otherwise. This allows us to separately evaluate whether the reaction of an agent is limited because of the architecture, or because the model learned that distant vehicles should be less affected by changes in the ego vehicle's trajectory. We estimate confidence intervals using scenario-level bootstrapping.
\section{Results}
\label{sec:results}

\begin{figure}[tb]
    \centering
    \includegraphics[width=1\linewidth]{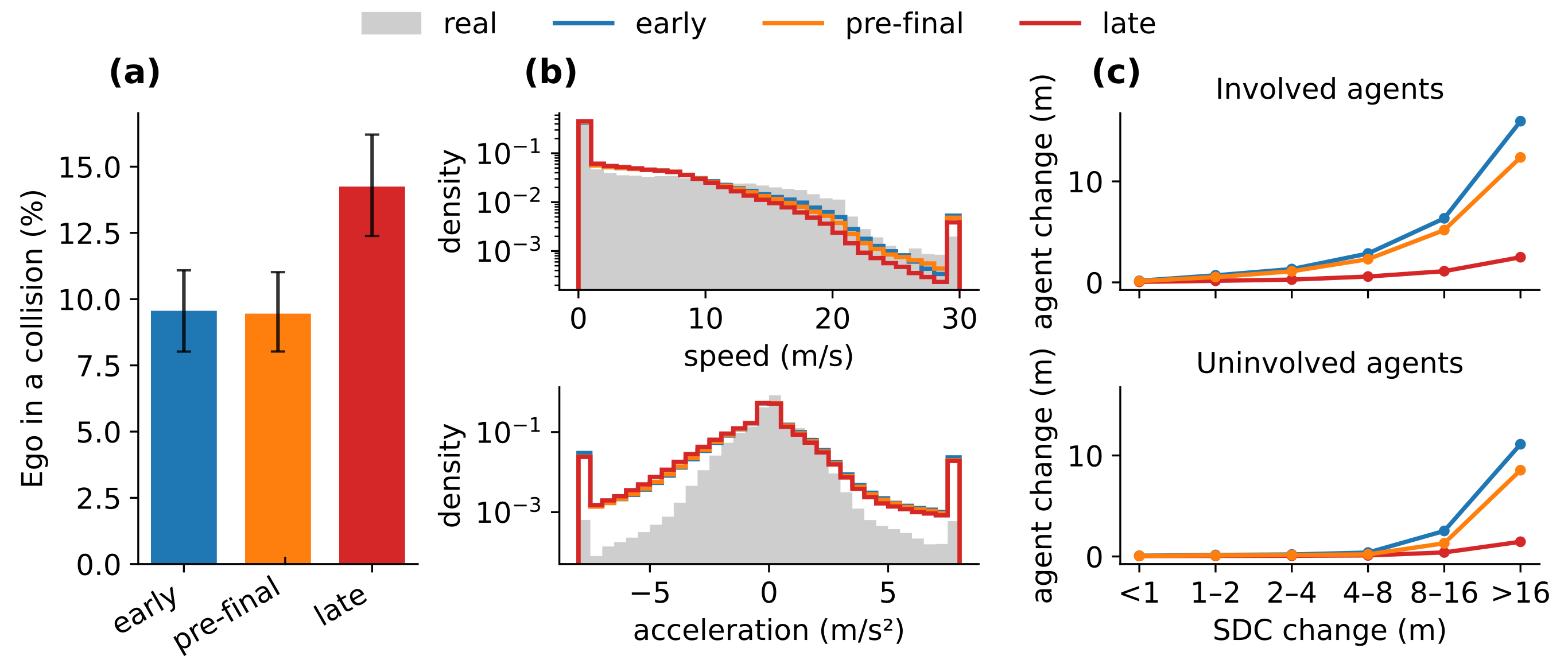}
    \caption{(a) Collision rates for the generated scenes. The real data have 0\% collision rate. (b) Distributions of speed and acceleration from the real data and from the three ablations. (c) Average change in the trajectory of  unconditioned agents as a function of the change in commanded trajectory under different commands.} 
    \label{fig:kinematics_and_collisions}
\end{figure}

\emph{Generation Quality.} \hspace{0.3ex}
Figure \ref{fig:example_trajectory} displays scenes generated multiple times on the same map, from the same past and command but with different initial noise.
The figure qualitatively shows that the trajectories of the unconditioned agents display higher diversity than those of the conditioned one. We find that the controlled agent follows the speed command to within 2\,km/h, while the rate of adherence to the directional command, estimated through human audit on 200 scenes, is around 90\% for geometrically feasible requests. Additionally, the alignment between the distributions of speeds and accelerations in Figure \ref{fig:kinematics_and_collisions} (b) suggests that the model has learned the basics of trajectory physics in all three cases, and that direct access to the condition does not simplify the task of generating physically realistic trajectories.
While the generated scenes exhibit an ego collision rate of around 10\% (see Figure \ref{fig:kinematics_and_collisions} (a)), indicating a remaining realism gap relative to the collision-free real data, this rate is comparable in scale to collision rates reported for learned multi-agent traffic simulators \cite{rowe2025scenariodreamer}.

\emph{Intervention Propagation.} \hspace{0.3ex}
Figure \ref{fig:kinematics_and_collisions} (c) displays the reaction of involved and uninvolved agents to modifications in the ego trajectory in the three ablations. In both cases, the agents in the late injection ablation react much less strongly. Moreover, uninvolved vehicles react much less than involved ones unless the ego moves at much higher speeds than in its ground-truth trajectory, which confirms the considerations above. The higher collision rate for the late ablation, together with the lower reactivity to changes in the commanded trajectory, suggests that the unconditioned vehicles find it easier to adapt to changes in the commanded trajectories when they have direct access to the conditioning command.

\begin{figure}
    \centering
    \includegraphics[width=1\textwidth]{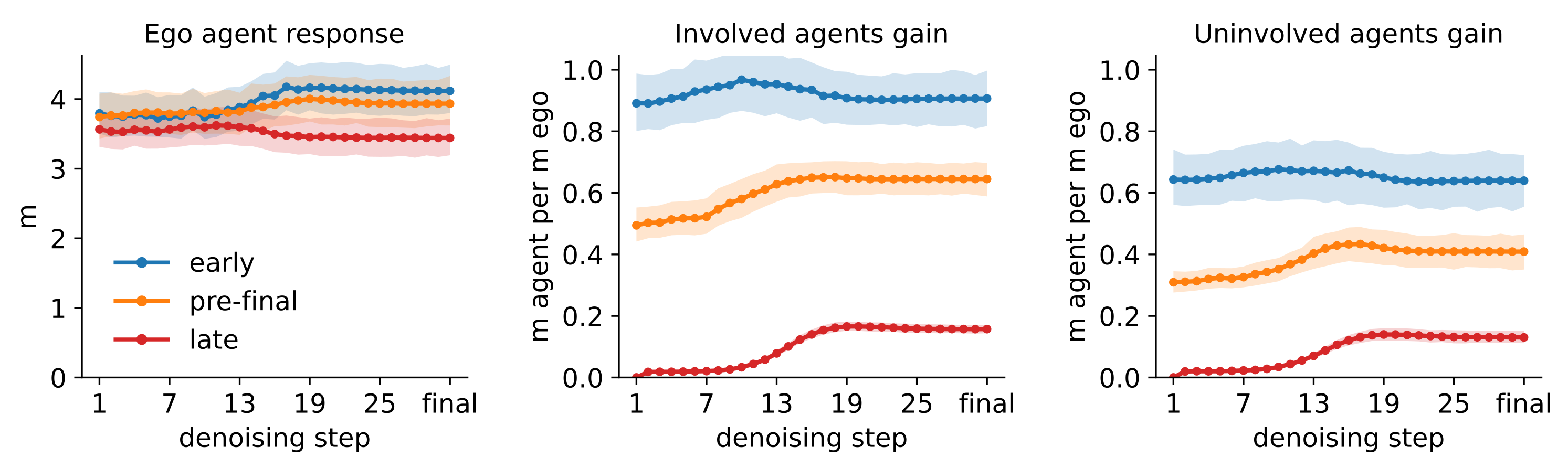}
    \caption{Command-induced responses across denoising steps: ego-agent response (left) and propagation gain for involved (middle) and uninvolved (right) agents. Gain denotes other-agent response normalized by the ego-agent response.}\label{fig:denoising}
\end{figure}

\emph{Propagation across Denoising Iterations.} \hspace{0.3ex}
Figure \ref{fig:denoising} shows the evolution of command induced trajectory differences across denoising steps.
In all three ablations, the response of the commanded agent remains approximately constant across steps, consistent with its direct access to the condition at every denoiser evaluation.
A similar pattern holds for unconditioned agents under early and pre-final conditioning, where inter-agent communication is available within each denoiser evaluation.
Under late conditioning, however, unconditioned agents initially respond less but become increasingly sensitive to the intervention over subsequent denoising steps, still maintaining a lower sensitivity overall, as observed above.

\section{Conclusions}
This work uses a conditional trajectory-generating model to study how the placement of a condition on a single agent affects its propagation through an iterative joint diffusion model. We show that conditioning before inter-agent communication produces substantially stronger responses in other vehicles than conditioning after the final inter-agent-attention operation. In contrast, changing the injection depth while retaining access to inter-agent attention has a much smaller effect. Repeated denoising nevertheless allows some of a late intervention to propagate indirectly through the evolving joint state. The immediately-before/after comparison isolates access to inter-agent communication from generic injection depth. These results suggest that target-level controllability alone is insufficient to characterize a local intervention, as similar target-level control does not imply a similar effect on the remaining agents. For scene editing, we suggest to prefer post-cross-attention conditioning to prioritize focal-agent control with limited effects on other agents, at the potential cost of reduced realism, whereas pre-cross-attention conditioning encourages the other agents to vary in function of the controlled agent's command.


\section{Acknowledgements}
The research leading to these results is funded by the German Federal Ministry for Economic Affairs and Energy within the project ``NXT GEN AI METHODS -- Generative Methoden f\"ur Perzeption, Pr\"adiktion und Planung.'' The authors would like to thank the consortium for the successful cooperation.

\begin{footnotesize}

\bibliographystyle{unsrt}
\bibliography{citations}

@inproceedings{RESET2023,
  author={Schmidt, Julian and Huissel, Pascal and Wiederer, Julian and others},
  booktitle={2023 IEEE Intelligent Vehicles Symposium (IV)}, 
  title={RESET: Revisiting Trajectory Sets for Conditional Behavior Prediction}, 
  year={2023},
  volume={},
  number={},
  pages={1-8},
  doi={10.1109/IV55152.2023.10186587}}

@InProceedings{Ren2026Fisher,
  title = 	 {{F}isher-Preserving Guidance: Training-Free Manifold Constraints for Safe Diffusion Control},
  author =       {Ren, Hao and Bi, Zetong and Zeng, Yiming and others},
  booktitle = 	 {Proceedings of the 43rd International Conference on Machine Learning},
  pages = 	 {104364--104390},
  year = 	 {2026},
  volume = 	 {306},
  series = 	 {Proceedings of Machine Learning Research},
  month = 	 {06--11 Jul},
  publisher =    {PMLR},
}

@inproceedings{song-etal-2026-diva,
    title = "{DIVA}: Exploiting Cross-Step Conditional Propagation for Visual Jailbreaks in Discrete Diffusion Vision-Language Models",
    author = "Song, Guorui  and Tang, Runqing  and Zhang, Jingye and others",
    booktitle = "Conference on Empirical Methods in Natural Language Processing",
    month = oct,
    year = "2026",
    address = "Budapest, Hungary",
    publisher = "Association for Computational Linguistics",
    url = "https://aclanthology.org/2026.emnlp-main.2295/",
    doi = "10.18653/2026.emnlp-main.2295",
    pages = "52202--52220",
    ISBN = "979-8-89176-459-0",
}

@INPROCEEDINGS{Tian2025DiC,
  author={Tian, Yuchuan and Han, Jing and Wang, Chengcheng and others},
  booktitle={2025 IEEE/CVF Conference on Computer Vision and Pattern Recognition (CVPR)}, 
  title={DiC: Rethinking Conv3x3 Designs in Diffusion Models}, 
  year={2025},
  volume={},
  number={},
  pages={2469-2478},
  doi={10.1109/CVPR52734.2025.00236}}

@inproceedings{Tolstaya2021,
  author={Tolstaya, Ekaterina and Mahjourian, Reza and Downey, Carlton and others},
  booktitle={2021 IEEE International Conference on Robotics and Automation (ICRA)}, 
  title={Identifying Driver Interactions via Conditional Behavior Prediction}, 
  year={2021},
  volume={},
  number={},
  pages={3473-3479},
  doi={10.1109/ICRA48506.2021.9561967}}

@inproceedings{niedoba2023djinn,
  author    = {Matthew Niedoba and Jonathan Wilder Lavington and Yunpeng Liu and
               others},
  title     = {A Diffusion-Model of Joint Interactive Navigation},
  booktitle = {Advances in Neural Information Processing Systems},
  year      = {2023},
  url       = {https://openreview.net/forum?id=2yXExAl0FW}
}

@conference{mariani2025,
author={Annajoyce Mariani and Kira Maag and Hanno Gottschalk},
title={VideoGAN-Based Trajectory Proposal for Automated Vehicles},
booktitle={Proceedings of the 18th International Conference on Agents and Artificial Intelligence - Volume 2: ICAART},
year={2026},
pages={1149-1156},
publisher={SciTePress},
doi={10.5220/0014229000004052},
isbn={978-989-758-796-2},
issn={2184-433X},
}

@INPROCEEDINGS{rowe2025scenariodreamer,
  author={Rowe, Luke and Girgis, Roger and Gosselin, Anthony and others},
  booktitle={2025 IEEE/CVF Conference on Computer Vision and Pattern Recognition (CVPR)}, 
  title={Scenario Dreamer: Vectorized Latent Diffusion for Generating Driving Simulation Environments}, 
  year={2025},
  volume={},
  number={},
  pages={17207-17218},
  doi={10.1109/CVPR52734.2025.01604}}

@inproceedings{Zhang2026_FasterDiffusion,
 author = {Zhang, Peiyuan and Chen, Yongqi and Huang, Haofeng and others},
 booktitle = {Advances in Neural Information Processing Systems},
 pages = {152509--152534},
 publisher = {Curran Associates, Inc.},
 title = {Faster Video Diffusion with Trainable Sparse Attention},
 volume = {38},
 year = {2025}
}

@inproceedings{NEURIPS2022_a98846e9,
 author = {Karras, Tero and Aittala, Miika and Aila, Timo and Laine, Samuli},
 booktitle = {Advances in Neural Information Processing Systems},
 doi = {10.52202/068431-1926},
 pages = {26565--26577},
 publisher = {Curran Associates, Inc.},
 title = {Elucidating the Design Space of Diffusion-Based Generative Models},
 url = {https://proceedings.neurips.cc/paper_files/paper/2022/file/a98846e9d9cc01cfb87eb694d946ce6b-Paper-Conference.pdf},
 volume = {35},
 year = {2022}
}

@misc{ho2022classifierfreediffusionguidance,
      title={Classifier-Free Diffusion Guidance}, 
      author={Jonathan Ho and Tim Salimans},
      year={2022},
      eprint={2207.12598},
      archivePrefix={arXiv},
      primaryClass={cs.LG},
      url={https://arxiv.org/abs/2207.12598}, 
}

@inproceedings{waymo,
author = {Sun, Pei and Kretzschmar, Henrik and Dotiwalla, Xerxes and others},
title = {Scalability in Perception for Autonomous Driving: Waymo Open Dataset},
booktitle = {Proceedings of the IEEE/CVF Conference on Computer Vision and Pattern Recognition (CVPR)},
month = {June},
year = {2020}
}

\end{footnotesize}

\end{document}